\documentclass[letterpaper, 10 pt, conference]{ieeeconf}
\usepackage{comment}
\usepackage{graphicx}
\usepackage{xcolor}
\usepackage{subcaption}
\usepackage{pgfplots}
\usepackage{amsmath, amssymb}
\pgfplotsset{compat=1.18}
 \usepackage{booktabs}
 \usepackage{multirow}
\usepackage{url}
\usepackage{eso-pic}
\usepackage[hidelinks]{hyperref}
\newcommand{\arxivfootnote}{%
  \AddToShipoutPictureBG*{%
    \AtPageLowerLeft{%
      \put(0,22){\makebox[\paperwidth][c]{%
        \parbox{0.82\paperwidth}{\centering\scriptsize
          Accepted for presentation at International Conference on Systems, Man, and Cybernetics (SMC 2026).\\
          The final published version is available on IEEE Xplore, DOI: \href{https://doi.org/10.1109/SMC63593.2026.11788319}{10.1109/SMC63593.2026.11788319}.\\[2pt]
          \copyright~2026 IEEE. Personal use of this material is permitted. Permission from IEEE must be obtained for all other uses, in any current or future media, including reprinting/republishing this material for advertising or promotional purposes, creating new collective works, for resale or redistribution to servers or lists, or reuse of any copyrighted component of this work in other works.%
        }}}}}}

\IEEEoverridecommandlockouts
\title{\LARGE \bf
Variational Autoencoder-Based Latent Space Alignment for Weakly Supervised Domain Adaptation in Chest X-Ray Classification
}

\author{
Ricardo Godoi Kurashiki$^{1}$,
Luiz Eduardo S. Oliveira$^{2}$, Eduardo C. de Almeida$^{2}$, and Andre Gustavo Hochuli$^{1}$ %
\thanks{*This study was supported by the National Council for Scientific and Technological Development (CNPq)  grants 302909/2022-2, 
444192/2024-7, 406030/2023-5, 401484/2025-4 and PIBPG CP 35/2023.}
\thanks{$^{1}$Pontifícia Universidade Católica do Paraná (PUCPR),  Graduate Program in Informatics (PPGIa), Curitiba - Brazil {\tt\small \{ricardo.gkurashiki,aghochuli\}@ppgia.pucpr.br}}
\thanks{$^{2}$Universidade Federal do Paraná (UFPR), Department of Informatics (DInf), Curitiba - Brazil {\tt\small \{luiz.oliveira, eduardo.almeida\}@ufpr.br}}
}

\begin{document}

\maketitle
\arxivfootnote

\thispagestyle{empty}
\pagestyle{empty}

\begin{abstract}

Deep learning has significantly advanced Computer-Aided Diagnosis (CAD), particularly in chest X-Ray analysis, achieving high accuracy; however, domain shift remains a key limitation, as distribution discrepancies between training and target data degrade performance (e.g., a model trained on data from one hospital often fails to generalize to another due to differences in acquisition protocols, equipment, and patient populations). Conventional domain adaptation strategies (e.g., transfer learning) are constrained by the high computational cost of model retraining, dependence on labeled target data, and catastrophic forgetting. This paper proposes a weakly supervised domain adaptation framework based on latent space alignment, employing a Variational Autoencoder (VAE) on compact feature embeddings extracted from a source-trained model. Class centroids are used as prototypes to guide target embeddings via a center loss, reducing intra-class variance and inter-domain discrepancy. Operating in a low-dimensional latent space reduces computational overhead compared to image-level adaptation or full retraining. Cross-dataset experiments on the Kermany and RSNA chest X-Ray datasets demonstrate performance recovery up to $\sim$92\%, while requiring only 20\%--40\% labeled target data and avoiding full model retraining, resulting in reduced computational cost and annotation effort.

\end{abstract}


\section{INTRODUCTION}
\label{sec:introduction}

Deep learning has become a central paradigm in medical image analysis, enabling substantial advances in Computer-Aided Diagnosis (CAD), particularly in chest X-Ray (CXR) classification, detection, and localization tasks. Despite strong performance, practical deployment remains limited by the scarcity of annotated data, as labeling requires expert radiological interpretation and is constrained by cost and privacy. 

A key challenge is domain shift: variations in scanners, acquisition protocols, and patient populations lead to distribution mismatches \cite{guan:2022:DomainAdaptationMedical}. Consequently, a model trained in one clinic or hospital may fail in another similar scenario with different imaging conditions, requiring costly retraining and limiting scalability.

A promising direction lies in domain adaptation strategies. Transfer learning, the most widely adopted approach, aims to improve data efficiency by leveraging pre-trained representations; however, it often requires adaptation to the target domain, which may induce catastrophic forgetting and degrade cross-domain generalization \cite{chen:2018:ContinualLearningAndCatastrophicForgetting}, while its reliance on image-space processing keeps computational costs high. In contrast, feature alignment-based approaches operate in the representation space by aligning source and target distributions \cite{guan:2022:DomainAdaptationMedical}, where autoencoders are particularly effective because they learn compact, structured latent representations that capture the underlying data distribution \cite{VAE-Alignment}.

In this vein, we propose a weakly supervised domain adaptation framework based on latent space alignment that projects target samples into the source representation without retraining the original model. A latent-space variational autoencoder aligns target embeddings with source prototypes, reducing domain discrepancy and enforcing intra-class compactness at low computational cost and with minimal target annotations.

Based on the above, we formulate the following research questions:

\textbf{RQ1.} Can a semi-supervised autoencoder-based alignment effectively adapt target domain data to a source-trained model without requiring retraining or extensive annotated target data?

\textbf{RQ2.} To what extent does latent space alignment reduce dependence on annotated target domain data while maintaining competitive classification performance?

\textbf{RQ3.} How does latent space alignment using autoencoders compare to source model retraining in terms of computational cost and resource efficiency?

\color{black}

To address these questions, we adopt a cross-dataset evaluation protocol using two state-of-the-art CXR datasets, Kermany \cite{kermany:2018:IdentifyingMedicalDiagnoses} and RSNA \cite{anouk:2018:rsnaPneumoniaChallenge}, which present distinct data distributions. Models are trained on each dataset as source domains and directly evaluated on the opposite target domain to quantify domain shift; subsequently, an autoencoder is trained on target data to align latent representations without updating source model parameters. Class imbalance is mitigated via balanced mini-batch sampling, with a strict data partitioning scheme to prevent leakage; performance is evaluated using standard classification metrics and computational efficiency.

The contributions are threefold: (i) a feature-space alignment method based on a latent variational autoencoder, avoiding image-space adaptation; (ii) elimination of source model retraining by operating on compact embeddings while preserving the original decision boundary, achieving strong performance with only 5\% labeled target data; and (iii) significant efficiency gains, with $\sim$98\% parameter reduction and $\sim$97\% GPU memory savings compared to full retraining.

\section{RELATED WORK}
\label{sec:related-work}

The literature on deep learning for medical image classification spans diverse imaging modalities and diagnostic tasks, with comprehensive overviews available in \cite{guan:2022:DomainAdaptationMedical, rehman:2021:SurveyMedicalImage}.

Kermany et al.~\cite{kermany:2018:IdentifyingMedicalDiagnoses} introduced a widely adopted pediatric chest X-ray dataset and demonstrated the effectiveness of transfer learning with Inception V3, establishing a standard benchmark for subsequent research.

Building upon this contribution, several methods have focused on improving performance through architectural and ensemble strategies. Kundu et al.~\cite{kundu:2021:PneumoniaDetectionChest} proposed a weighted ensemble of CNNs, while Prakash et al.~\cite{prakash:2023:StackedELPneumonia} employed stacked learning with deep features. Other approaches explored backbone modifications~\cite{arulananth:2024:ClassificationPaediatricPneumonia}, comparative analyses of pretrained models~\cite{maniruzzaman:2024:PneumoniaPredictionUsing}, and attention mechanisms~\cite{rashid:2025:EnhancedLearningPneumonia}, consistently achieving accuracies close to 97--98\%.

Despite strong in-domain performance, these methods are typically evaluated under the same training and test distributions, limiting generalization to unseen datasets. As noted by Guan and Liu~\cite{guan:2022:DomainAdaptationMedical}, domain adaptation is essential in medical imaging due to the scarcity and cost of annotations, motivating approaches that focus on efficient alignment with limited supervision.

In this context, Feng et al.~\cite{feng:2022:DeepSupervisedDomain} proposed a Deep Supervised Domain Adaptation (DSDA) framework for pneumonia diagnosis on private clinical datasets, employing a shared feature extractor with task-specific heads and enforcing cross-domain alignment via intra-class compactness and inter-class separability. However, DSDA requires end-to-end retraining with joint access to source and target data, resulting in high computational cost and limited scalability. Its reliance on pairwise cross-domain interactions and labeled target data further limits its applicability in low-supervision and multi-domain settings.

Harada et al.~\cite{harada:2023:ClusterGuidedSemiSupervisedDomain} proposed a cluster-guided semi-supervised domain adaptation method, evaluated on cervical cancer WSIs, to handle class imbalance. While effective, the approach relies on iterative clustering and end-to-end retraining of the CNN, which increases computational cost and sensitivity to cluster quality, particularly in medical imaging scenarios with heterogeneous distributions.

Li et al. \cite{li:2023:UnsupervisedDomainAdaptation} proposed an unsupervised domain adaptation framework based on a VAE, performing multi-level alignment via global latent distribution matching, class-level prototype-based contrastive learning, and adversarial output-space alignment. 

Despite cross-domain evaluations, the discussed methods use heterogeneous protocols (often with private datasets and inconsistent splits), limiting reproducibility and fair comparison. They also rely on end-to-end retraining or complex objectives (e.g., pairwise, clustering, adversarial), resulting in high computational cost and limited scalability. In contrast, the proposed method adopts a standardized protocol on well-established datasets and aligns in a fixed latent space using source prototypes, thereby avoiding retraining and reducing complexity.
\section{Proposed Method}
\label{sec:proposed_method}

\begin{figure*}[!htb]
    \centering
    \includegraphics[width=1\linewidth]{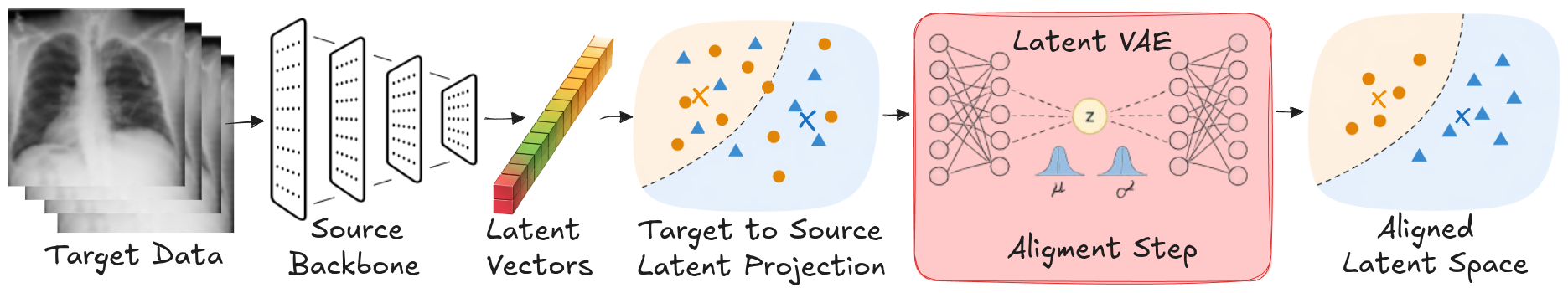}
    \caption{Proposed Variational Autoencoder-based latent space alignment. Target images are mapped to the source latent space via a frozen, source-trained backbone, yielding representations misaligned with the source decision boundary ({-}{-}{-}). A latent-dimensional VAE aligns these embeddings to the source distribution, guided by class prototypes ($X$) and a small set of labeled target samples, producing a latent space consistent with the original decision boundary.}
    \label{fig:proposed_method}
\end{figure*}

We propose a weakly supervised domain adaptation approach based on latent space alignment, reducing reliance on annotated target data while avoiding retraining of the original model, as illustrated in Fig.~\ref{fig:proposed_method}.

The approach employs uses a deep model trained on a labeled source domain in the image space. This model acts as a frozen backbone for feature extraction and classification, preserving the learned decision boundary in the latent space across scenarios. To address domain shift at the classifier boundary, target samples are projected into the source latent space using an alignment stage. Here, a latent VAE learns a mapping to shift target embeddings toward source-domain prototypes, guided by a few labeled target samples. This restores class separability, consistent with the original decision boundary.

\begin{figure}[!htpb]
    \centering
    \includegraphics[width=1\linewidth]{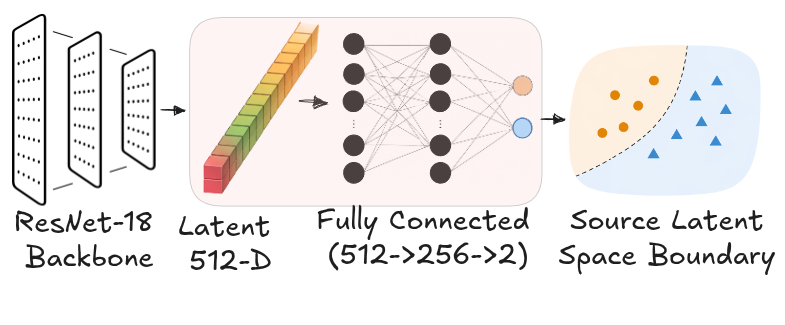}
    \caption{Source-domain model architecture: a fine-tuned ResNet-18 backbone extracts features, followed by a lightweight classifier}
    \label{fig:source_model}
\end{figure}

\subsection{Source-Domain Model Architecture}\label{sec:source_model}

The model comprises a convolutional backbone for feature extraction, followed by a lightweight classifier operating on a compact latent representation, as depicted in Figure \ref{fig:source_model}. The backbone is based on a ResNet-18 model pre-trained on ImageNet. Several state-of-the-art architectures, including the well-known MobileNet, VGG, DenseNet, and EfficientNet, were also evaluated in this study. Empirical results indicate that ResNet-18 provides a favorable trade-off between representational capacity and computational efficiency, corroborating the findings reported in \cite{kundu:2021:PneumoniaDetectionChest}, where ResNet-18 achieved the best performance as a standalone model prior to its inclusion in the ensemble. 

Given an input image, the backbone extracts a feature map, which is projected to a 512-dimensional embedding via global average pooling. This embedding defines the feature space used for both classification and subsequent alignment.

For the classification task, a fully connected head is placed on top of the backbone, consisting of two layers (512 and 256 units) with ReLU activations and interleaved dropout ($p=0.2$), followed by a final linear layer mapping to the output space. This design yields a compact architecture in which the backbone encodes high-level features, and the classifier operates in the latent space.

\textbf{Training Parameters.} During training, all layers of the model are unfrozen \cite{kundu:2021:PneumoniaDetectionChest}, and source-domain samples are used to optimize the network. The model is trained using the Adam optimizer with an initial learning rate of $10^{-4}$ for up to $500$ epochs. Early stopping is employed with a patience of $20$ epochs based on the validation loss. Additionally, a learning rate scheduler is applied, reducing the learning rate by a factor of $0.5$ after $5$ consecutive epochs without improvement in the validation loss.

Due to class imbalance, a balanced mini-batch strategy~\cite{shimizu:2018:BalancedMiniBatchTraining} was adopted to ensure class-uniform sampling. To mitigate repeated exposure of minority samples, online data augmentation was applied using geometric transformations: random rotation in $[-10^\circ, +10^\circ]$, zoom in $[0.8, 1.2]$, and horizontal flipping with probability $0.5$. The adopted augmentation strategy preserves anatomical structures and does not alter morphology, intensity distributions, or clinically relevant patterns of organs and bones.


\subsection{Variational Autoencoder based Latent Space Alignment}\label{sec:vae_aligment}

As depicted in Figure \ref{fig:proposed_method} (Alignment Step), this work introduces a variational autoencoder (VAE) to align target representations with the source domain. The VAE operates on 512-dimensional feature embeddings extracted from the frozen backbone. The encoder consists of two fully connected layers ($512 \rightarrow 128 \rightarrow 128$) with LeakyReLU activations. The output is projected into a probabilistic 64-dimensional latent space via two parallel layers estimating the mean $\mu \in \mathbb{R}^{64}$ and log-variance $\log\sigma^2 \in \mathbb{R}^{64}$. A latent vector is sampled using the reparameterization trick, $z = \mu + \sigma \odot \varepsilon$, where $\varepsilon \sim \mathcal{N}(0, I)$ and $\sigma = \exp(0.5 \cdot \log\sigma^2)$.

The decoder mirrors the encoder structure ($64 \rightarrow 128 \rightarrow 128 \rightarrow 512$), producing the reconstructed embedding $\hat{x}$. The model outputs $(\hat{x}, z, \mu, \log\sigma^2)$, enabling optimization via a composite loss.

Source-domain prototypes are precomputed as class centroids in the embedding space and used as alignment anchors. Let $\mathcal{D}_s = \{(x_i^s, y_i^s)\}_{i=1}^{N_s}$ denote the labeled source domain, and let $\phi(\cdot)$ be a fixed feature extractor. The prototype of class $k \in \{1, \dots, K\}$ is defined as:
\begin{equation}
\mathbf{c}_k = \frac{1}{|\mathcal{D}_s^k|} \sum_{(x_i^s, y_i^s) \in \mathcal{D}_s^k} \phi(x_i^s),
\end{equation}
where $\mathcal{D}_s^k = \{(x_i^s, y_i^s) \in \mathcal{D}_s \mid y_i^s = k\}$.

Given a target sample $x^t$, its embedding is $\mathbf{z}^t = \phi(x^t)$. A variational autoencoder (VAE) is trained to map $\mathbf{z}^t$ into an aligned latent representation. The encoder parameterizes a posterior distribution $q_\theta(\mathbf{h} \mid \mathbf{z}^t)$, modeled as a Gaussian:
\begin{equation}
q_\theta(\mathbf{h} \mid \mathbf{z}^t) = \mathcal{N}\left(\boldsymbol{\mu}(\mathbf{z}^t), \mathrm{diag}(\boldsymbol{\sigma}^2(\mathbf{z}^t))\right),
\end{equation}
where $\mathbf{h}$ is sampled via the reparameterization trick. The decoder reconstructs $\hat{\mathbf{z}}^t = g_\psi(\mathbf{h})$.

The training objective is defined as a composite loss:
\begin{equation}
\mathcal{L} = \lambda_{\text{KL}} \, \mathcal{L}_{\text{KL}} + \lambda_{\text{align}} \, \mathcal{L}_{\text{align}},
\end{equation}
where:


\textbf{(i) Kullback--Leibler divergence:}
\begin{equation}
\mathcal{L}_{\text{KL}} = D_{\text{KL}}\left(q_\theta(\mathbf{h} \mid \mathbf{z}^t) \,\|\, \mathcal{N}(\mathbf{0}, \mathbf{I})\right),
\end{equation}

\textbf{(ii) Alignment loss (center-based):}
\begin{equation}
\mathcal{L}_{\text{align}} = \left\| \hat{\mathbf{z}}^t - \mathbf{c}_{y^t} \right\|_2^2,
\end{equation}
where $\mathbf{c}_{y^t}$ denotes the source-domain prototype associated with class label $y^t$, and $\hat{\mathbf{z}}^t$ represents the transformed (aligned) target embedding, and $\lambda_{\text{KL}}$ and $\lambda_{\text{align}}$ are weighting factors (used in the overall objective) that balance latent space regularization and alignment strength.

In contrast to conventional VAEs, the reconstruction term is omitted, as the objective is not input fidelity but distribution alignment. Instead, a center-based alignment loss \cite{wen:2016:DiscriminativeFeatureLearning} is introduced to enforce proximity between transformed target embeddings and source-domain prototypes, while the KL divergence term regularizes the latent space to maintain stable and well-structured representations.

The model is trained under a label-limited target setting, where only a subset $\mathcal{D}_t^l \subset \mathcal{D}_t$ is used to compute $\mathcal{L}_{\text{align}}$, whereas $\mathcal{L}_{\text{KL}}$ is evaluated over all target samples. This formulation encourages alignment with source-domain prototypes while preserving the global structure of the latent space.  A comprehensive analysis of the impact of annotated target data is presented in Section~\ref{sec:experiments}.

\textbf{Training Parameters.} Training is performed using the Adam optimizer with a learning rate of $10^{-4}$, a batch size of 64, and a maximum of 500 epochs, with early stopping applied at a patience of 10 epochs monitoring the validation loss. The $\lambda_{\text{KL}}$ and $\lambda_{\text{align}}$ are empirically set to 0.1 and 0.9, respectively, to prioritize cross-domain alignment while maintaining sufficient latent space regularization for stable training\footnote{Code is available at \url{https://github.com/RicardoKurashiki/VAE-1D-Domain-Adaptation}}

\subsection{Chest X-Ray Datasets}\label{sec:datasets}
The study employs two widely used chest X-ray datasets with distinct characteristics and data distributions \cite{kermany:2018:IdentifyingMedicalDiagnoses, kundu:2021:PneumoniaDetectionChest, maniruzzaman:2024:PneumoniaPredictionUsing, arulananth:2024:ClassificationPaediatricPneumonia}. The Kermany dataset \cite{kermany:2018:IdentifyingMedicalDiagnoses} comprises 5,856 pediatric annotated chest X-ray images acquired during routine clinical examinations at the Guangzhou Women and Children’s Medical Center, including 4,273 pneumonia cases and 1,583 normal samples.

The second dataset is contructed from the RSNA Pneumonia Detection Challenge \cite{anouk:2018:rsnaPneumoniaChallenge}, released by the Radiological Society of North America (RSNA) on Kaggle, containing 27,794 anotated chest X-ray images, 20,672 normal and 7,122 pneumonia

\begin{table}[!htb]
\centering
\caption{Summary of datasets and class imbalance.}
\label{tab:datasets_summary}
\begin{tabular}{l c c c c}
\hline
\textbf{Dataset} & \textbf{Total} & \textbf{Normal (\%)} & \textbf{Pneumonia (\%)} \\
\hline
Kermany & 5,856 & 1,583 (27.1\%) & 4,273 (72.9\%)  \\
RSNA    & 27,794 & 20,672 (74.4\%) & 7,122 (25.6\%) \\
\hline
\end{tabular}
\end{table}

\begin{figure}[htbp]
    \centering
    
    \begin{subfigure}[b]{0.23\columnwidth}
        \centering
        \includegraphics[width=\linewidth]{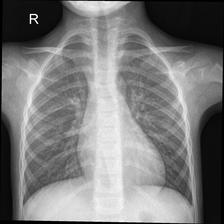}
        \caption{}
    \end{subfigure}
    \begin{subfigure}[b]{0.23\columnwidth}
        \centering
        \includegraphics[width=\linewidth]{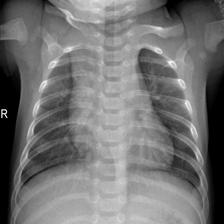}
        \caption{}
    \end{subfigure}
    \begin{subfigure}[b]{0.23\columnwidth}
        \centering
        \includegraphics[width=\linewidth]{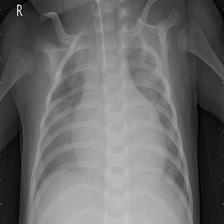}
        \caption{}
    \end{subfigure}
    \begin{subfigure}[b]{0.23\columnwidth}
        \centering
        \includegraphics[width=\linewidth]{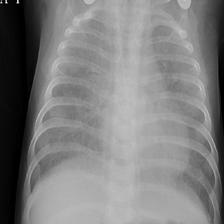}
        \caption{}
    \end{subfigure}
    
    \vspace{2mm}
    
    \begin{subfigure}[b]{0.23\columnwidth}
        \centering
        \includegraphics[width=\linewidth]{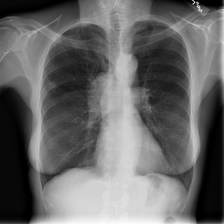}
        \caption{}
    \end{subfigure}
    \begin{subfigure}[b]{0.23\columnwidth}
        \centering
        \includegraphics[width=\linewidth]{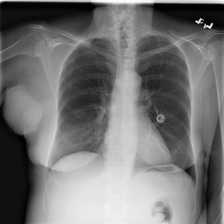}
        \caption{}
    \end{subfigure}
    \begin{subfigure}[b]{0.23\columnwidth}
        \centering
        \includegraphics[width=\linewidth]{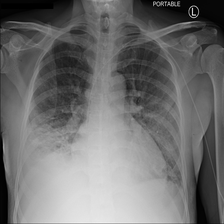}
        \caption{}
    \end{subfigure}
    \begin{subfigure}[b]{0.23\columnwidth}
        \centering
        \includegraphics[width=\linewidth]{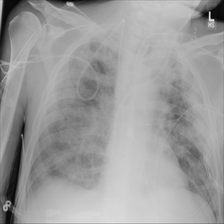}
        \caption{}
    \end{subfigure}

    \caption{Chest X-ray samples  from the Kermany (first row) and RSNA (second row) datasets. In each row, panels (a,b,e,f) correspond to normal cases, and panels (c,d,g,h) correspond to pneumonia (lung opacity) cases, illustrating inter-dataset variability and domain shift.}
    
    \label{fig:datasets}
\end{figure}

As summarized in Table~\ref{tab:datasets_summary}, the datasets exhibit contrasting class imbalance patterns, which, together with variations in imaging acquisition protocols, contribute to domain shift and degrade cross-dataset generalization. Figure \ref{fig:datasets} presents representative chest X-ray samples from the Kermany and RSNA datasets, highlighting visual variability across domains.

\section{Experiments}\label{sec:experiments}

To ensure a fair evaluation, the experimental protocol is organized into three stages. First, the source-trained classifier is benchmarked against state-of-the-art models to establish a source domain performance close to the state of the art. Second, cross-dataset evaluation between Kermany\cite{kermany:2018:IdentifyingMedicalDiagnoses} and RSNA\cite{anouk:2018:rsnaPneumoniaChallenge} is conducted to quantify domain shift, followed by latent space alignment results under varying levels of target annotation. Finally, the computational cost of the proposed pipeline is discussed. Throughout the results section, findings are discussed in relation to RQ1--RQ3, as defined in Section~\ref{sec:introduction}.

\subsection{Source-Domain Model Performance}\label{sec:source_performance}

In this section, we report the performance of the sources models described in Section~\ref{sec:source_model}. The models are trained and evaluated independently on both datasets, RSNA and Kermany, to establish strong in-domain baselines and enable a fair assessment of generalization.

The dataset (Section~\ref{sec:datasets}) is partitioned into training, validation, and test sets using an 80--10--10 split, consistent with prior work~\cite{prakash:2023:StackedELPneumonia, rashid:2025:EnhancedLearningPneumonia}. This stratified protocol maximizes the number of samples available for learning robust source-domain feature representations, while preserving sufficient validation and test sets for reliable model selection and unbiased performance evaluation. The training procedure and hyperparameters follow Section~\ref{sec:source_model}.

Table~\ref{tab:model_comparison_combined} compares the proposed source models with state-of-the-art methods on the Kermany and RSNA datasets, aiming to validate their effectiveness as reliable baselines. Rather than outperforming all prior work, the results demonstrate competitive performance, supporting their use for subsequent cross-domain and alignment experiments.

On Kermany, the model achieves 97.61\% accuracy, remaining competitive with established approaches~\cite{kermany:2018:IdentifyingMedicalDiagnoses, maniruzzaman:2024:PneumoniaPredictionUsing}, although slightly below recent ensemble-based methods~\cite{prakash:2023:StackedELPneumonia, rashid:2025:EnhancedLearningPneumonia}. On RSNA, it attains 82.55\% accuracy, comparable to the ResNet-18 baseline of Kundu et al.~\cite{kundu:2021:PneumoniaDetectionChest}, which is adopted due to its consistent evaluation across both datasets. 

Since many state-of-the-art methods do not provide publicly available trained models, establishing competitive and reproducible source models is essential for controlled evaluation of domain shift and latent space alignment. 

Moreover, although the methods in~\cite{feng:2022:DeepSupervisedDomain, harada:2023:ClusterGuidedSemiSupervisedDomain, li:2023:UnsupervisedDomainAdaptation} report strong results, direct comparison is limited, as they rely on non-standard or private datasets.

\begin{table}[hbt!]
\caption{Comparison of source-model with state-of-the-art methods on the Kermany and RSNA datasets}
\label{tab:model_comparison_combined}
\centering
\resizebox{\columnwidth}{!}{%
\begin{tabular}{lcccc}
\hline
\textbf{Kermany Dataset} &
\textbf{Acc. (\%)} &
\textbf{Prec. (\%)} &
\textbf{Rec. (\%)} &
\textbf{F1 (\%)} \\ 
\hline
Kermany et al.~\cite{kermany:2018:IdentifyingMedicalDiagnoses} & 92.80 & -- & 93.20 & -- \\
Maniruzzaman et al.~\cite{maniruzzaman:2024:PneumoniaPredictionUsing} & 95.06 & -- & 97.43 & -- \\
Arulananth et al.~\cite{arulananth:2024:ClassificationPaediatricPneumonia} & 97.03 & 97.00 & 99.00 & -- \\
Kundu et al.~\cite{kundu:2021:PneumoniaDetectionChest} & 97.29 & 98.31 & 98.29 & 98.30 \\
\textbf{Resnet-18 (Ours)} & \textbf{97.61} & \textbf{97.32} & \textbf{96.53} & \textbf{96.92} \\
Prakash et al.~\cite{prakash:2023:StackedELPneumonia} & 98.30 & 99.29 & 98.36 & 98.83 \\
Rashid et al.~\cite{rashid:2025:EnhancedLearningPneumonia} & 98.64 & 98.00 & 98.50 & 98.50 \\ 
\hline
\\
\multicolumn{5}{c}{} \\[-6pt]
\hline
\textbf{RSNA Dataset} &
\textbf{Acc. (\%)} &
\textbf{Prec. (\%)} &
\textbf{Rec. (\%)} &
\textbf{F1 (\%)} \\ 
\hline
\textbf{Resnet-18 (Ours)} & \textbf{82.55} & \textbf{77.11} & \textbf{79.57} & \textbf{78.14} \\
Kundu et al.~\cite{kundu:2021:PneumoniaDetectionChest} & 84.98 & 85.55 & 85.37 & 85.46 \\
\hline
\end{tabular}%
}
\end{table}

\subsection{Alignment Approach Evaluation}
\label{sec:cross_domain}

To assess the proposed VAE-based alignment approach and address RQ1 and RQ2 (Section~\ref{sec:introduction}), the VAE-architecture is optimized directly on 1D latent representations extracted using the frozen source backbone, with the objective of mapping target embeddings into the source feature space and enforcing consistency with the learned decision boundary.

Training is conducted in the latent space under a label-limited setting. Source centroids are computed from the source training split and kept fixed. The VAE is optimized using target training embeddings, where labeled samples guide alignment toward source centroids, while the KL term regularizes all samples as discussed in Section \ref{sec:vae_aligment}. The portion of labeled target data is varied from 5\% to 100\% to support the analysis of RQ2. Model selection relies on the target validation split, and the test set remains unseen, ensuring unbiased evaluation. The data split remains consistent with that defined in Section~\ref{sec:source_model}.

\begin{table}[hbt!]
\caption{Domain adaptation performance with varying proportions of labeled target data (5\%–100\%). Baseline denotes in-domain performance, while Cross indicates direct cross-domain evaluation without alignment.}
\label{tab:domain_adaptation_combined}
\centering
\resizebox{\columnwidth}{!}{%
\begin{tabular}{llcccc}
\hline
\multicolumn{6}{c}{Source: Kermany, Target: RSNA} \\ \hline
\textbf{Split} & \textbf{Samples} & \textbf{Accuracy} & \textbf{Precision} & \textbf{Recall} & \textbf{F1-Score} \\ \hline
Baseline & - & 97.61\% & 97.32\% & 96.53\% & 96.92\% \\
Cross & - & 51.31\% & 65.14\% & 65.94\% & 51.29\% \\ \hline
5\% & 1,111 & 79.81\% & 73.50\% & 73.13\% & 73.31\% \\
10\% & 2,223 & 80.17\% & 73.98\% & 73.78\% & 73.88\% \\
20\% & 4,447 & 80.57\% & 74.52\% & 74.97\% & 74.74\% \\
40\% & 8,894 & 81.29\% & 75.58\% & 73.80\% & 74.59\% \\
80\% & 17,788 & 81.22\% & 75.36\% & 75.54\% & 75.45\% \\
100\% & 22,235 & 81.11\% & 75.22\% & 74.82\% & 75.02\% \\ \hline
\multicolumn{6}{c}{} \\[-6pt] \hline
\multicolumn{6}{c}{Source: RSNA, Target: Kermany} \\ \hline
\textbf{Split} & \textbf{Samples} & \textbf{Accuracy} & \textbf{Precision} & \textbf{Recall} & \textbf{F1-Score} \\ \hline
Baseline & - & 82.55\% & 77.11\% & 79.57\% & 78.14\% \\
Cross & - & 37.61\% & 62.04\% & 56.64\% & 36.29\% \\ \hline
5\% & 233 & 79.66\% & 77.84\% & 85.31\% & 77.97\% \\
10\% & 467 & 81.37\% & 78.43\% & 85.46\% & 79.37\% \\
20\% & 934 & 83.93\% & 80.56\% & 87.62\% & 81.97\% \\
40\% & 1,869 & 81.03\% & 78.85\% & 86.45\% & 79.32\% \\
80\% & 3,739 & 85.13\% & 81.69\% & 88.84\% & 83.25\% \\
100\% & 4,684 & 92.14\% & 88.69\% & 93.62\% & 90.59\% \\ \hline
\end{tabular}%
}
\end{table}

Table~\ref{tab:domain_adaptation_combined} analyzes the sensitivity of the proposed alignment approach to the amount of labeled target data under bidirectional transfer scenarios.

\begin{figure}[!htb]
    \centering
    \includegraphics[width=1\linewidth]{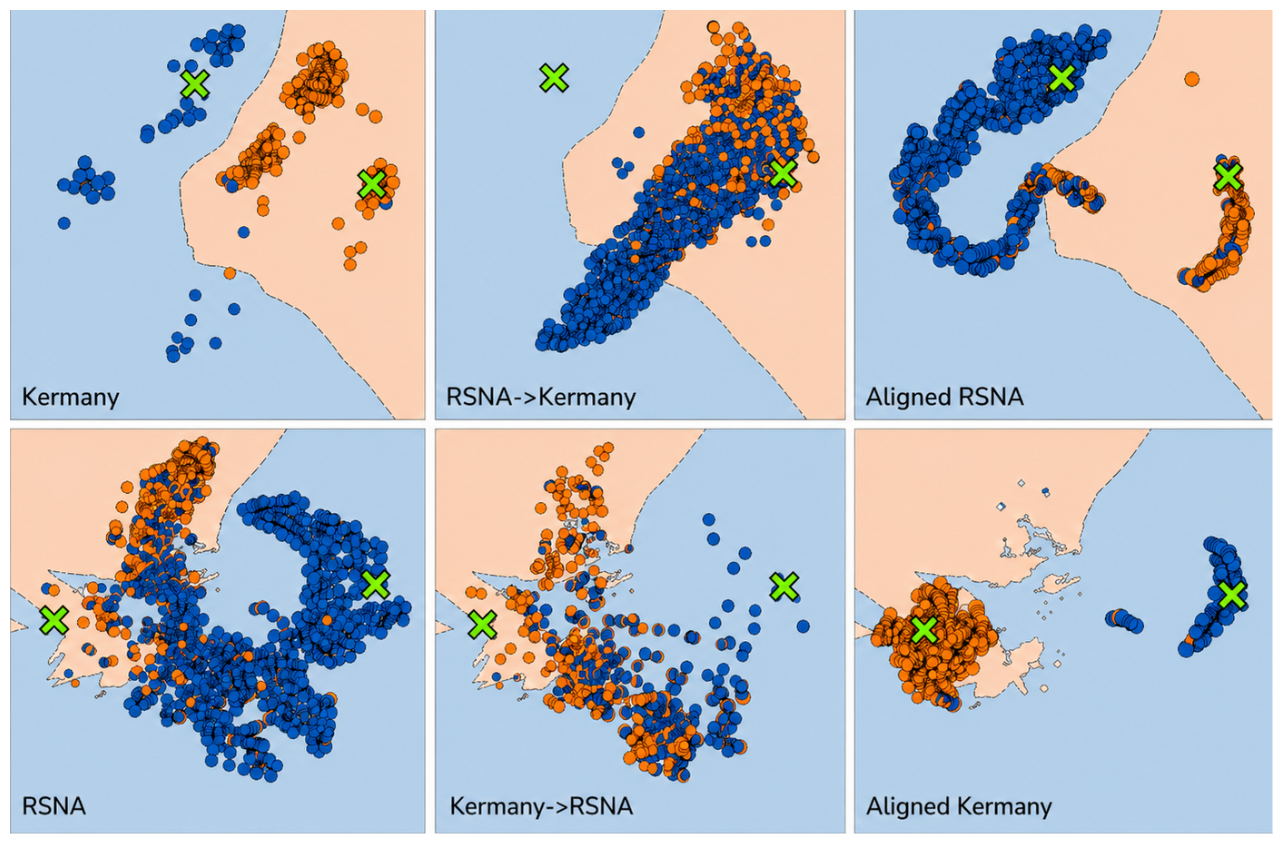}
    \caption{t-SNE ($perplexity=30$) visualization of source and target embeddings before and after alignment. Left: in-domain (source) distributions. Middle: cross-domain projections showing distribution shift. Right: aligned target embeddings, exhibiting improved compactness and alignment with source-domain class prototypes and decision boundaries. Blue circles denote normal cases, orange circles denote pneumonia, and green crosses represent source-domain prototypes used for alignment.}

    \label{fig:tsne_scenarios}
\end{figure}

For the RSNA target scenario, the proposed alignment increases accuracy from 51.31\% to 79.81\% with only 5\% labeled data. Performance then plateaus near 81\%, remaining below the 97.61\% in-domain baseline. Nevertheless, these results demonstrate that the proposed alignment is effective, even though RSNA is a more challenging target domain than Kermany. This is shown by the lower performance reported in Table~\ref{tab:model_comparison_combined} and the domain discrepancy illustrated in Figure~\ref{fig:tsne_scenarios}.

In the Kermany aligned to RSNA boundaries, the domain shift is severe, as reflected by the low cross-domain baseline (37.61\% accuracy). Nevertheless, the proposed alignment still yields a substantial improvement with only 5\% labeled target data, increasing accuracy to 79.66\%, and further reaching 92.14\% with the full target training set, surpassing the in-domain baseline (82.55\%). These results suggest that, although RSNA represents a heterogeneous domain, the proposed alignment effectively maps Kermany samples into the target latent space, enabling the model to learn a robust decision boundary. 

For both scenarios, performance saturates beyond 20\%--40\% supervision, with marginal fluctuations at higher ratios. This behavior suggests diminishing returns once the latent alignment is sufficiently learned, with minor variations attributed to optimization noise and the fixed prototype assumption.


\textbf{Qualitative Analisys}. As illustrated in Figure \ref{fig:tsne_scenarios}, the projections provide a qualitative view of the embedding space across domains. In the same-domain scenarios, the source-trained representations exhibit well-structured clusters aligned with the decision boundary. However, cross-domain projections reveal a significant distribution shift, where target samples become dispersed and overlap across classes, explaining the observed performance degradation.

Notably, the RSNA domain presents a more complex and less separable structure even in the in-domain setting, which is consistent with its lower baseline performance. This intrinsic complexity amplifies the domain shift when transferring from Kermany, leading to more pronounced degradation.

After alignment, target-domain embeddings become more compact and are shifted toward the source-domain prototypes, restoring class separability. This distributional convergence reduces inter-domain discrepancy and directly explains the performance recovery reported in Table~\ref{tab:domain_adaptation_combined}, as the frozen source-trained classifier operates on representations that are better aligned with its original decision boundary.

\textbf{Computational Cost.} Table~\ref{tab:computational_metrics} compares the computational requirements of training the classification backbone and the proposed alignment module (RQ3). The VAE incurs a substantially lower \emph{training} cost, with approximately 98.36\% fewer trainable parameters than ResNet-18. This is reflected in resource usage, particularly in GPU memory, which decreases from 850 MB to 32 MB ($\approx$96.24\%), while CPU memory is reduced by 152 MB ($\approx$9.52\%). The additional overhead introduced by the method occurs only at inference, due to the extra forward pass through the VAE, and remains negligible compared to the cost of full model retraining.

Importantly, the source model does not require retraining for each new target domain. Instead, only the lightweight VAE is optimized, making the approach computationally efficient and scalable across domains, while preserving the original decision boundary of the source classifier.

\textbf{Limitations.} Although effective, the proposed framework may require adaptation for different imaging modalities or anatomical regions, where domain shifts can be substantially larger. Its performance also relies on a discriminative source latent space and representative target annotations.

\begin{table}[hbt!]
\caption{Comparison of computational cost between the source domain backbone and the proposed VAE-based alignment module}

\label{tab:computational_metrics}
\centering
\resizebox{\columnwidth}{!}{%
\begin{tabular}{lccc}
\hline
\textbf{Model}                   & \textbf{Trainable Params} & \textbf{Peak CPU (MB)} & \textbf{Peak GPU (MB)} \\ \hline
ResNet-18               & 11,571,010           & 1,596          & 850            \\
VAE                     & 189,568              & 1,444          & 32             \\ \hline
\end{tabular}%
}
\end{table}
\section{CONCLUSIONS}
\label{sec:conclusion}

This work investigates a weakly supervised domain adaptation approach based on latent space alignment using a variational autoencoder, enabling effective adaptation of target-domain data to a source-trained model without retraining the classifier (\textbf{RQ1}), and achieving competitive performance as evidenced by substantial recovery in cross-domain scenarios. By aligning target embeddings to source-domain prototypes, the method enables reuse of the learned decision boundary while mitigating the effects of distribution shift.

Furthermore, the results show that competitive performance can be achieved with only a small fraction of labeled target data (\textbf{RQ2}). In particular, initial gains are observed with $\sim$5\%--10\% of annotated samples, while improvements saturate beyond approximately $\sim$20\% supervision. This highlights the effectiveness of latent space alignment in reducing annotation requirements, which is critical in medical imaging applications.

Finally, the proposed approach provides a computationally efficient alternative to source model retraining (\textbf{RQ3}). The alignment module requires over $\sim$98\% fewer parameters and significantly reduces GPU memory usage, while preserving performance close to in-domain baselines. Importantly, the source model remains frozen, and only the lightweight VAE is trained for each new domain, making the approach scalable and practical.

Overall, the results indicate that latent space alignment is an effective, lightweight, and scalable solution for domain adaptation. 
Future work will evaluate the approach across broader clinical settings and explore alternative alignment strategies.

\bibliographystyle{IEEEtran}

\bibliography{references}

\end{document}